\documentclass{article}
\usepackage{aibl_arxiv}
\usepackage{amsmath,amssymb,mathtools}
\usepackage{booktabs,array,tabularx}
\usepackage{graphicx,float}
\usepackage{multirow,placeins,url,wrapfig}
\hypersetup{pdftitle={DuET-MD: Training-Free Rare-Event Steering for Frozen Molecular Dynamics Surrogates},pdfauthor={Sejin Na; Wooyeol Lee; Kyungsu Kim},allcolors=black}
\colorlet{aiblteal}{black}
\colorlet{aibllink}{black}
\newcommand{\method}{\textsc{DuET-MD}}

\newcommand{\ind}{\mathbf{1}}

\DeclareMathOperator{\ESS}{ESS}

\newcolumntype{Y}{>{\raggedright\arraybackslash}X}

\begin{document}
\addtocontents{toc}{\protect\setcounter{tocdepth}{-1}}
\aiblmaketitle
  {DuET-MD: Training-Free Rare-Event Steering for Frozen Molecular Dynamics Surrogates}
  {Sejin Na$^{1}$, Wooyeol Lee$^{1}$, Kyungsu Kim$^{1,\dagger}$}
  {$^{1}$Seoul National University\\[0.15em]
   {\small $^{\dagger}$Corresponding author: \texttt{kyskim@snu.ac.kr}}}
  {Protein dynamics is central to understanding biological function,
while atomistic molecular dynamics simulation is too costly to observe
rare transitions across high free-energy barriers.
Recent MD surrogates accelerate trajectory generation by learning
ps-to-ns finite-lag transitions, but faster propagation alone does not
solve rare-event sampling:
their default rollouts remain dominated by common transitions,
making rare conformational transitions difficult to observe.
We introduce DuET-MD, a training-free inference-time framework for
steering frozen iterative MD surrogates.
DuET-MD couples two particle processes along distinct inference axes:
the internal decoder steps of next-frame generation and the physical-time
steps of trajectory evolution.
Within each next-frame generation, inner particles use guidance and
intermediate resampling to discover promising transitions before frame
completion. Across physical time, an outer particle process uses
the selected frame together with an estimated local normalizer to
properly weight and resample competing trajectory prefixes.
This enables path conditioning without retraining the surrogate.
Across protein-folding and cryptic-pocket-opening tasks, DuET-MD
increases the recovery of rare-transition candidates over default
surrogate rollouts under matched decoder-sampling budgets.
We further evaluate geometric validity and mechanistic ordering
not encoded in the steering objective.
DuET-MD thus extends accelerated MD surrogates from fast rollout
to training-free rare-transition sampling.}
  {}

\section{Introduction}
\label{sec:introduction}

Molecular dynamics (MD) simulation generates atomistic trajectories by propagating molecular systems under physics-based force fields, providing a fundamental tool for characterizing protein motions underlying biological function ~\citep{mccammon1977dynamics}.
Its practical timescale is nevertheless constrained by two fundamental
difficulties. First, conventional atomistic MD typically requires
$1$--$2$~fs integration time steps to resolve fast
atomic motions and maintain numerical
stability~\citep{hopkins2015hmr}. Second, many
biologically meaningful processes, including conformational switching,
loop rearrangement, cryptic-pocket opening, and ligand binding or
unbinding, require transitions across high free-energy barriers and
therefore occur rarely~\citep{lindorff2011folding,bemelmans2026slice,dror2011binding,izrailev1997smd}.
Consequently, observing such events may
require an impractically large number of integration steps.

Recent MD-surrogate models seek to address the first limitation by
learning finite-lag molecular transitions from simulation trajectories.
Instead of resolving every femtosecond-scale integration step, these
models generate next conformations over substantially longer time
intervals, enabling trajectory rollouts without explicitly simulating
every intervening integration step
~\citep{klein2023timewarp,schreiner2023ito,yu2025unisim,
antoniadis2026platito,shen2025confrover,yu2026pvb}.

Longer transition intervals, however, do not by themselves eliminate the
rare-event problem. A surrogate trained on reference trajectories
learns the transition patterns represented in the training data.
Biologically relevant paths may therefore remain unlikely to emerge under
default rollout, even when the surrogate propagates molecular
configurations much faster than conventional
MD~\citep{cheng2026implicitbias}.
Enhanced-sampling methods address rare-event sampling by biasing molecular exploration toward otherwise rarely visited conformational regions and transitions. 
Representative approaches include umbrella
sampling~\citep{torrie1977umbrella}, steered molecular
dynamics~\mbox{\citep{izrailev1997smd}}, and
metadynamics~\citep{laio2002metadynamics}. Related ideas have also
been introduced into diffusion-based conformational and
equilibrium-ensemble
generators~\citep{richman2025conformix,xie2026eds}.
Unlike MD surrogates, however, these ensemble
generators do not directly yield temporally ordered molecular
trajectories.

Applying enhanced sampling to pretrained diffusion-based MD surrogates is
non-trivial. Unlike explicit MD integrators, these models typically do not provide
an underlying force, potential energy, or tractable marginal transition
density~\citep{shen2025confrover,yu2026pvb}, making conventional biasing
schemes difficult to apply directly. We therefore seek a training-free
steering strategy that retains the frozen surrogate as an MD-derived transition
prior while directing sampling toward low-probability transitions that are
rarely exposed by default rollout. In this way, inference-time control
leverages the transition knowledge already learned from MD trajectories
without retraining the backbone or learning an auxiliary guidance model.

\begin{wrapfigure}{r}{0.53\textwidth}
    \centering
    \vspace{-8pt}
    \includegraphics[width=\linewidth]{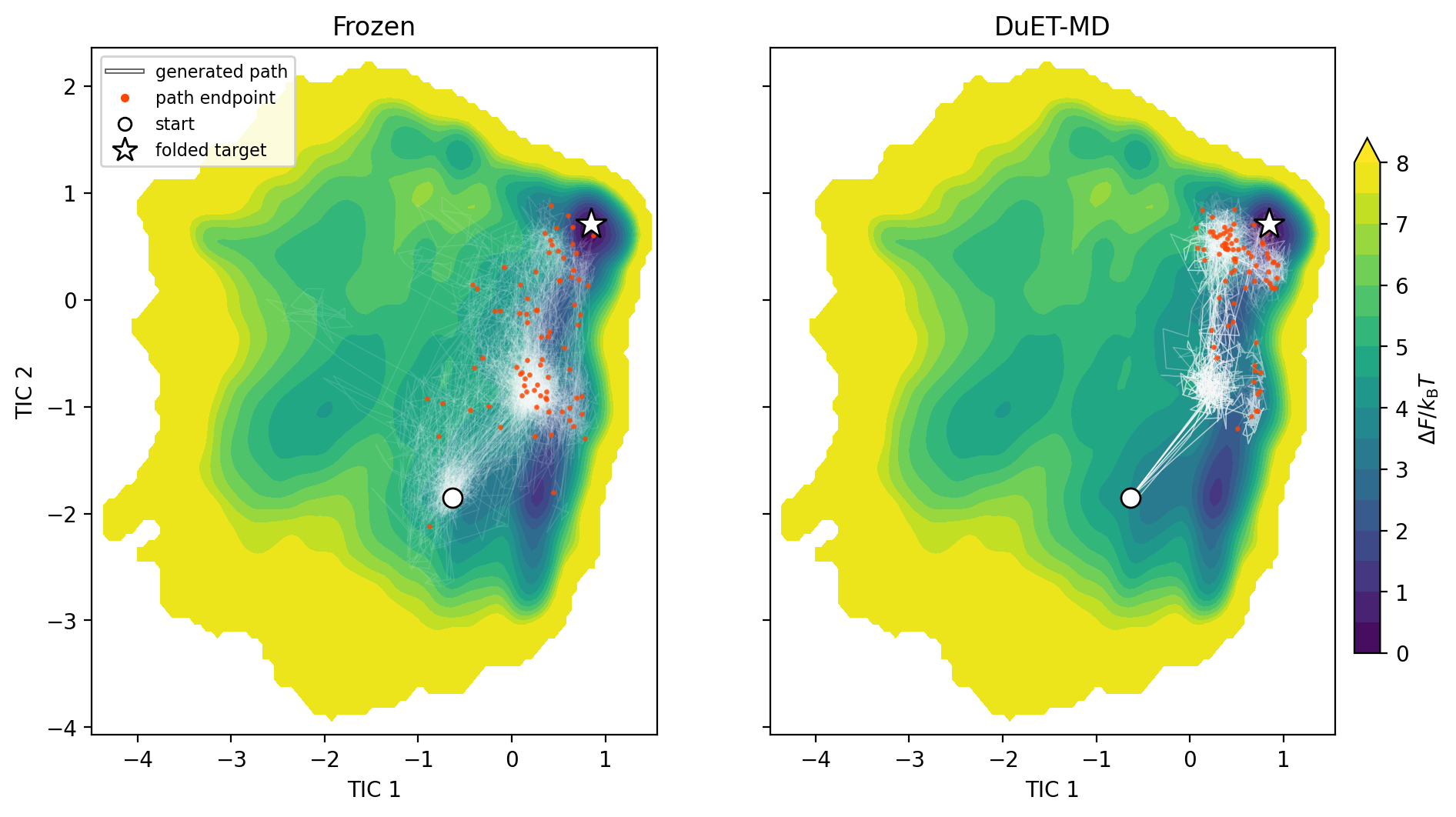}
    \caption{Representative BBA folding-directed trajectories in a fixed TICA landscape.}
    \label{fig:intro_tica}
    \vspace{-12pt}
\end{wrapfigure}
We introduce \method{}, which performs particle steering across two distinct
inference axes, referred to as clocks: internal decoder iterations within
next-frame generation and successive physical-time transitions (Fig.~\ref{fig:duet_method}).
At the \emph{internal generation clock}, gradient-based guidance and
particle resampling redirect computation toward promising next-frame 
candidates before completion. At the \emph{physical trajectory
clock}, an outer particle process uses the selected next frame and its local
normalizer estimate to update and resample competing trajectory prefixes.
This coupling adapts Feynman--Kac steering and the
proper-weighting construction of Nested
SMC~\citep{singhal2025fksteering,
naesseth2015nested,chanchu2026ddnsmc} to frozen diffusion-based MD
surrogates, enabling training-free rare-transition steering without additional training (Fig.~\ref{fig:intro_tica}).

Our contributions are threefold:
\begin{itemize}
\item We formulate rare-transition steering of frozen iterative MD
surrogates as a two-clock sequential inference problem. The internal
generation clock controls how each next frame is proposed before
completion, while the physical trajectory clock maintains competing
trajectory prefixes over successive surrogate transitions. This
separation exposes a proposal bottleneck that cannot be resolved by
trajectory-level selection alone when useful completed proposals are
rare.

\item We demonstrate improved recovery of target-directed, geometrically
valid transition candidates across fast-folding and cryptic-pocket
steering tasks. \method{} consistently improves over unconditioned
rollout and provides additional gains over complete-frame selection in
regimes where useful next-frame proposals are difficult to obtain.

\item Beyond task success, we show on cryptic-pocket systems that the
generated trajectories recapitulate MD-observed conformational
rearrangements that are not directly encoded in the steering objective,
providing evidence that \method{} exploits the MD-derived transition
structure learned by the frozen surrogate rather than merely satisfying
the prescribed steering coordinate.

\end{itemize}

\section{Related Work}
\label{sec:related_work}

\paragraph{Protein dynamics emulators and trajectory generation.}
Timewarp learns time-coarsened flow proposals, while implicit transfer
operators learn stochastic transitions across temporal resolutions
~\citep{klein2023timewarp,schreiner2023ito}.
EquiJump and UniSim use stochastic interpolants for molecular
transitions~\citep{costa2024equijump,yu2025unisim}.
Transferability is further studied through TITO and protein-language-model
conditioning of implicit transfer operators
~\citep{vigueradiez2026tito,antoniadis2026platito}.
ConfRover combines temporal autoregression with an
$\mathrm{SE}(3)$-aware diffusion
decoder~\citep{shen2025confrover}. PVB instead realizes
finite-lag transitions through a variational encoder and an augmented
stochastic bridge~\citep{yu2026pvb}. MDGen treats molecular
trajectories as generative objects and supports forward simulation
and endpoint-conditioned transition-path
generation~\citep{jing2024mdgen}.
MarS-FM constructs MSM-guided training pairs across metastable
states beyond observed fixed-lag transitions, enabling more
efficient exploration of underrepresented conformations
~\citep{kapusniak2026marsfm}.
GeoTDM models geometric trajectories with equivariant spatiotemporal
diffusion kernels~\citep{han2024geotdm}.
Other trajectory generators combine reference and motion guidance
or structure pretraining with temporal alignment
~\citep{cheng2025fourddiffusion,iyengar2026alignstructures}.
These studies establish
state-conditioned and trajectory-level generation. We build on that
capability rather than learning a new dynamics model, and study
particle control within and across successive calls to a frozen
next-frame generator.

\paragraph{Inference-time control of biomolecular generators.}
BioEmu models protein equilibrium conformational ensembles
rather than time-ordered trajectories~\citep{lewis2025bioemu}.
ConforMix uses twisted diffusion sampling, structural filtering, and
optional reweighting to explore underrepresented conformations
in pretrained generators, including BioEmu~\citep{richman2025conformix}.
Enhanced Diffusion Sampling develops biased ensemble generation and
statistical reweighting for rare-state exploration and free-energy
estimation~\citep{xie2026eds}.
These approaches demonstrate inference-time access to underexplored
conformational states. Unlike these ensemble-level methods,
\method{} targets time-ordered trajectories generated by successive
applications of a frozen state-conditioned MD transition kernel.
Dynamics-emulator control also includes learned history-aware
biases~\citep{cheng2026implicitbias} and PVB's adjoint-matching
finetuning~\citep{yu2026pvb}.
DuET-MD instead couples decoder-level steering with
trajectory-level particle inference, without surrogate
finetuning or auxiliary controller training.

\paragraph{Feynman--Kac steering and nested inference.}
Weighted-ensemble methods redistribute weighted trajectory replicas
during stochastic dynamics~\citep{zhang2010weightedensemble}.
Twisted Diffusion Sampling and general Feynman--Kac steering establish
particle-based conditional generation with intermediate
potentials~\citep{wu2023tds,singhal2025fksteering},
while Feynman--Kac Correctors study weighting and resampling for
diffusion-model compositions and guidance~\citep{skreta2025fkc}.
Nested SMC establishes the selected-sample--normalizer interface for
embedding approximate inner sampling in an outer particle
method~\citep{naesseth2015nested}. Discrete-diffusion NSMC
further develops predictive-normalizer weighting for inference-time
reward control~\citep{chanchu2026ddnsmc}. The locally adapted
proposal, telescoping potentials, and proper-weighting identity
used below follow this line of work.

\section{Problem Formulation}
\label{sec:problem}

\subsection{Frozen State-Conditioned Dynamics Surrogate}

Let $x_0\in\mathcal X$ denote the fixed starting conformation and
$c_0$ the backbone-specific initial context.
Depending on the surrogate, $c_0$ may be determined solely by $x_0$
or may include additional preceding context frames. For $t\geq1$, let
$H_t=(x_0,x_1,\ldots,x_t)$ denote the generated physical trajectory
prefix, and let $c_{t-1}$ denote the model-specific context constructed
from $c_0$ and $H_{t-1}$. Let $q(x_t\mid c_{t-1})$ denote the frozen finite-lag transition
distribution of the surrogate.
Repeated application of this transition induces the path distribution
\begin{equation}    Q(x_{1:T}\mid x_0,c_0)
    =
    \prod_{t=1}^{T}
    q(x_t\mid c_{t-1}),
    \label{eq:base_path}
\end{equation}
where $T$ is the physical trajectory horizon. 

Each transition is generated through an iterative stochastic decoder.
Let \(Y_{t,\ell}\) denote the intermediate decoder state at internal
step \(\ell\in\{0,\ldots,L\}\), where \(L\) is the number of decoder steps.
The reverse generation process is
\begin{equation}    Y_{t,L}\rightarrow\cdots\rightarrow
    Y_{t,\ell}\rightarrow Y_{t,\ell-1}
    \rightarrow\cdots\rightarrow Y_{t,0}\mapsto x_t.
    \label{eq:inner_chain}
\end{equation}
Here, $t$ indexes the \emph{physical trajectory clock}, whereas
$\ell$ indexes the \emph{internal generation clock}.
The final decoder state $Y_{t,0}$ is mapped to the next
molecular conformation $x_t$.

\subsection{User-Specified Steering Potential}

We encode a user-specified steering condition $\mathcal P$ through a
positive state-based potential
\begin{equation}    \psi_t(x_t)>0,
    \label{eq:prefix_potential}
\end{equation}
which measures the compatibility of the generated conformation with
the desired condition. The resulting terminal path target is
\begin{equation}    Q_{\mathcal P}(x_{1:T}\mid x_0,c_0)
    \propto
    Q(x_{1:T}\mid x_0,c_0)\,
    \psi_T(x_T),
    \label{eq:path_target}
\end{equation}
with a finite, nonzero normalizing constant.

For sequential inference, positive intermediate potentials define the
Feynman--Kac targets~\citep{delmoral2006smc}
\begin{equation}    \gamma_t(H_t)
    =
    Q(x_{1:t}\mid x_0,c_0)\,
    \psi_t(x_t),
    \label{eq:intermediate_target}
\end{equation}
with $\psi_0\equiv 1$. Intermediate potentials guide particle allocation
during generation, while the terminal target remains specified by
$\psi_T$. In our experiments, $\psi_t$ measures either folded-state
proximity or local-contact disruption.

\section{Method}
\label{sec:method}

\subsection{Dual-Clock Particle Inference}

\begin{figure}[t]
    \centering
    
    \includegraphics[
        width=\linewidth,
        trim=100 30 120 30,
        clip
    ]{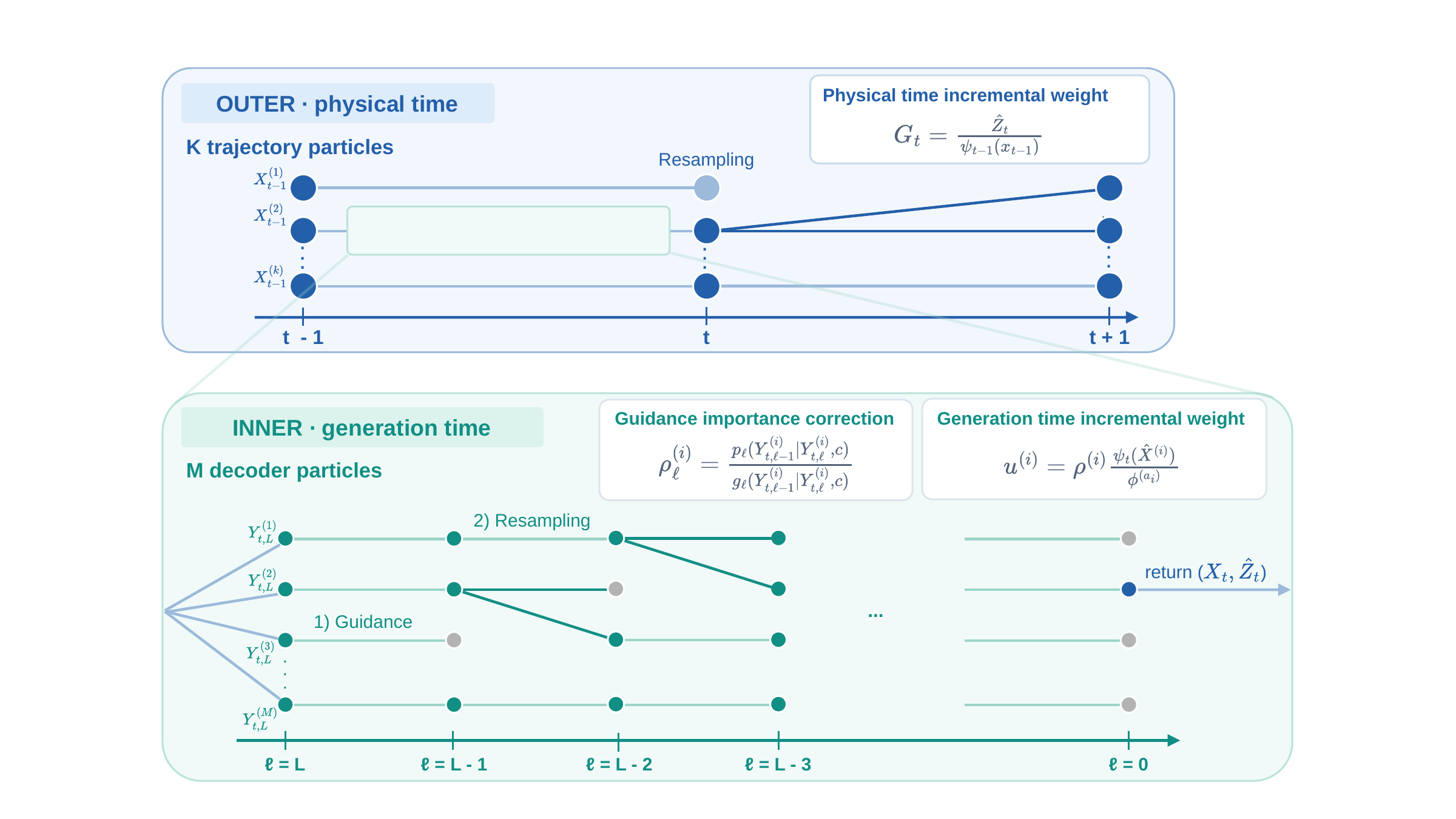}
    \caption{
        Overview of \method{}'s dual-clock particle inference.
At each physical-time step, each of the $K$ outer trajectory
        particles runs an inner sampler with $M$ decoder particles.
        Inner sampling combines guidance, importance correction,
        and intermediate resampling.
For each outer particle, the inner sampler returns a selected
        next frame and an estimated local normalizer,
        $(X_t,\widehat Z_t)$.
    }
    \label{fig:duet_method}
    \vspace{-5pt}
\end{figure}

\method{} maintains $K$ outer particles along the
\emph{physical trajectory clock}. For each outer particle, $M$ inner
particles operate along the \emph{internal generation clock} to steer
the iterative generation of one next frame. Let $Y_{t,\ell}^{(i)}$ denote the decoder state of inner particle
$i\in\{1,\ldots,M\}$ at physical step $t$ and internal step $\ell$.
We omit the outer-particle index for notational simplicity.
The inner sampler returns a selected completed frame together with a local normalizer
estimate, which are passed to the outer sampler through the Nested-SMC
proper-weighting construction
~\citep{naesseth2015nested}. Figure~\ref{fig:duet_method} illustrates the overall inference procedure.

Without inner adaptation, a next frame is sampled directly as
\begin{equation}    x_t\sim q(\cdot\mid c_{t-1}),
\end{equation}
with the standard physical-time incremental weight
\begin{equation}    G_t^{\mathrm{outer}}
    =
    \frac{
        \psi_t(x_t)
    }{
        \psi_{t-1}(x_{t-1})
    }.
    \label{eq:outer_weight}
\end{equation}
This Feynman--Kac update propagates compatibility information across
physical time~\citep{delmoral2006smc}, but can only retain next frames
that have already been proposed by $q$. Rare transitions may therefore
remain inaccessible at finite sampling budgets even under strong
selection.

For a parent context $c$, the ideal locally adapted proposal is
\begin{equation}    r_t(x\mid c)
    =
    \frac{
        q(x\mid c)\psi_t(x)
    }{
        Z_t(c)
    },
    \label{eq:ideal_inner}
\end{equation}
where
\begin{equation}    Z_t(c)
    =
    \mathbb E_{X\sim q(\cdot\mid c)}
    \left[
        \psi_t(X)
    \right].
    \label{eq:local_normalizer}
\end{equation}
Here, $Z_t(c)$ summarizes the one-step compatibility available from
the current parent. \method{} approximates this adapted transition
inside the frozen iterative decoder without evaluating the marginal
next-frame density.

\subsection{Guided Inner Feynman--Kac Sampler}
\label{sec:one_checkpoint}

Within the iterative decoder, we use the predicted-clean structure
to evaluate the steering potential. At selected stochastic decoder
steps, the gradient of this potential biases the native score or drift
toward higher compatibility, yielding a guided proposal~\citep{chung2023dps,wu2023tds}. The guidance strength $\eta$ scales the gradient
correction to the native bridge drift in PVB or the
translation score in ConfRover. The exact guided updates and proposal corrections are detailed
in Appendix~\ref{app:backbones}. Let
$p_\ell$ and $g_\ell$ denote the base and guided transition densities,
respectively, at internal step $\ell$. Because guidance changes the
proposal but not the desired target, the importance correction over
a decoder segment $\mathcal S$ is
\begin{equation}    \rho(\mathcal S)
    =
    \prod_{\ell\in\mathcal S}
    \frac{
        p_\ell(Y_{t, \ell-1}\mid Y_{t,\ell},c)
    }{
        g_\ell(Y_{t, \ell-1}\mid Y_{t,\ell},c)
    }.
    \label{eq:guidance_correction}
\end{equation}
Unguided steps have $g_\ell=p_\ell$ and therefore contribute no
proposal correction. The specific guided transition depends on the
surrogate architecture, while the same importance-correction principle
applies in both backbones.

\par\begingroup
We first consider a single intermediate checkpoint, defined as
a selected decoder step at which inner particles are weighted
and resampled. At a fixed checkpoint step $\ell$, we write
$Y^{(i)} := Y_{t,\ell}^{(i)}$ and let $\widehat X^{(i)}$
denote its predicted-clean conformation. We suppress the fixed indices $t$ and $\ell$
for notational simplicity.
Define
\begin{equation}    \phi^{(i)}
    =
    \psi_t(\widehat X^{(i)}),
    \label{eq:checkpoint_potential}
\end{equation}
and let $\rho^{(i)}$ denote the proposal correction accumulated from the
start of the decoder to this checkpoint. The checkpoint weights are
\begin{equation}    u^{(i)}
    =
    \rho^{(i)}\phi^{(i)}.
    \label{eq:checkpoint_weight}
\end{equation}
The checkpoint states are resampled according to $u^{(i)}$ and continued
with independent continuation noise.
 For continuation $i$, let $a_i$
be its checkpoint ancestor and $\bar\rho^{(i)}$ the proposal correction
accumulated from that checkpoint to the completed frame $X^{(i)}$. The endpoint correction is
\begin{equation}    v^{(i)}
    =
    \bar\rho^{(i)}
    \frac{
        \psi_t(X^{(i)})
    }{
        \phi^{(a_i)}
    }.
    \label{eq:endpoint_correction}
\end{equation}
The potential ratio retains the intended clean-frame tilt, while
$\rho^{(i)}$ and $\bar\rho^{(i)}$ correct for the guided proposal.

The resulting local normalizer estimate is
\begin{equation}    \widehat Z_t
    =
    \left(
        \frac1M\sum_{i=1}^{M}u^{(i)}
    \right)
    \left(
        \frac1M\sum_{i=1}^{M}v^{(i)}
    \right),
    \label{eq:one_checkpoint_zhat}
\end{equation}
and one completed frame is selected according to
\begin{equation}    \Pr(J=i)
    =
    \frac{v^{(i)}}{\sum_{j=1}^{M} v^{(j)}}.
    \label{eq:final_selection}
\end{equation}
The inner sampler selects the completed frame $X_t := X^{(J)}$
and returns the properly weighted pair
$(X_t,\widehat Z_t)$ to the outer particle system.
\par\endgroup

With multiple checkpoints, the same update is applied sequentially:
each incremental weight combines the proposal correction accumulated
since the previous checkpoint with the ratio between the current
potential and that of its selected ancestor. When every intermediate checkpoint is followed by resampling, the local normalizer estimate is the product of the mean incremental
weights. The full
construction and proper-weighting derivation are given in
Appendix~\ref{app:proper_weighting}.

\subsection{Outer Trajectory Weighting and Resampling}
\label{sec:coupling}

By the Nested-SMC proper-weighting construction
~\citep{naesseth2015nested}, the selected frame $X_t$
and local normalizer estimate $\widehat Z_t$ returned
by the inner sampler yield the physical-time
incremental weight
\begin{equation}    G_t
    =
    \frac{
        \widehat Z_t
    }{
        \psi_{t-1}(x_{t-1})
    }.
    \label{eq:coupled_weight}
\end{equation}

For each outer particle, we append the selected frame, update the
backbone context, and multiply its previous weight by $G_t$.
After normalization, trajectory--context pairs are resampled when the
outer resampling criterion is met, and descendants continue with
independent future randomness.

\section{Experiments}
\label{sec:experiments}

\subsection{Experimental Setup}
\label{sec:experimental_setup}

\paragraph{Frozen Backbones and Baselines.}
We evaluate \method{} with two pretrained MD surrogates,
PVB~\citep{yu2026pvb} and ConfRover~\citep{shen2025confrover},
keeping all backbone parameters frozen and retaining each model's
native transition lag and decoder discretization.
We compare against \textbf{Frozen}, the unconditioned rollout of the
pretrained surrogate, and \textbf{Complete Nested (CN)}, a
complete-frame Nested-SMC control
~\citep{naesseth2015nested,chanchu2026ddnsmc} that performs selection
only after multiple next-frame candidates have been fully generated.
\textbf{\method{}} instead performs gradient-based guidance and particle
resampling within the iterative decoder before frame completion,
together with trajectory-level weighting and resampling across
physical time.

\paragraph{Tasks.}
We consider two complementary conformational steering tasks.
First, folding-directed generation shows whether a frozen MD surrogate
can be steered from a fixed starting conformation toward a known folded
region without retraining. We measure progress in a fixed
two-dimensional time-lagged independent component analysis (TICA)
space~\citep{perezhernandez2013tica}, using the distance to a folded
reference as the steering coordinate. The TICA representation is fixed
from reference trajectories and is not refitted to generated samples.
We evaluate this setting on the fast-folding proteins BBA, WW-domain,
and NTL9~\citep{lindorff2011folding}.

Moreover, we perform cryptic-pocket opening tasks to evaluate local
conformational steering. Following the local-contact collective
variable (CV) design of
SLICE~\citep{bemelmans2026slice}, we define task-specific CVs from predefined side-chain contacts surrounding the
region of interest and steer their separation, without specifying a
target holo conformation. We study PRMT5, PRMT6, and SMARCA2 as known
cryptic-pocket systems, with ubiquitin as a negative control.
Task-specific CVs, potentials, evaluation criteria, and generation
settings are described in the following sections and
Appendix~\ref{app:evaluation}.

\subsection{Protein Folding}
\label{sec:folding}

\paragraph{Setup and metrics.}
We evaluate folding-directed trajectory generation on three
fast-folding proteins, BBA, WW-domain, and NTL9
~\citep{lindorff2011folding}. For each protein, we define a fixed
two-dimensional time-lagged independent component analysis (TICA)
projection $z(\cdot)$~\citep{perezhernandez2013tica} and a folded
reference $x^\star$. The steering potential is
\begin{equation}    d(x)=\|z(x)-z(x^\star)\|_2,\qquad
    \log\psi_t(x_t)
    =
    -a\left(\frac{d(x_t)}{d(x_0)}\right)^2.
    \label{eq:folding_reward}
\end{equation}
The TICA transforms and folded references are fixed before generation
and are not fitted to generated trajectories.

We report valid-hit fractions, final native-contact recovery $Q$, and
whole-path geometric validity. Native-contact recovery $Q$ measures the fraction of
contacts in the folded reference that are recovered in the generated
structure.  A valid hit requires satisfying the protein-specific TICA
criterion together with whole-path validity. A trajectory is considered
valid only if every generated frame satisfies
(i) non-adjacent C$\alpha$ distances $\geq1.0$\,\AA{} and
(ii) adjacent C$\alpha$ distances $\leq5.50$\,\AA{}.
These criteria assess coarse geometric integrity rather than full
atomistic physical validity. Backbone-specific horizons, TICA
features, hit criteria, potential coefficients, and detailed sampling
and evaluation settings are provided in
Appendix~\ref{app:folding_setup}.

\begin{table}[t]
    \centering
    
    \caption{
        Folding-directed trajectory generation on fast-folding proteins.
        Values are run-level means $\pm$ 95\% CI half-widths.
        Best target-reaching and structural-agreement results are shown in bold. Dashes indicate metrics not reported for settings with
        negligible whole-path geometric validity.
    }
    \label{tab:folding_main}

    \setlength{\tabcolsep}{4pt}
    \renewcommand{\arraystretch}{1.15}
    
    \fitbox{\begin{tabular}{@{}llccccc@{}}
        \toprule
        & & & &
        \multicolumn{3}{c}{Path validity (\%) $\uparrow$} \\
        \cmidrule{5-7}
        Protein
        & Method
        & \shortstack{Valid hit\\(\%) $\uparrow$}
        & \shortstack{Native-contact\\recovery $Q \uparrow$}
        & \shortstack{Non-adj. C$\alpha$\\$\geq1.0$\,\AA}
        & \shortstack{Adj. C$\alpha$\\$\leq5.50$\,\AA}
        & Joint \\
        \midrule

        \multicolumn{7}{@{}l}{\textbf{(a) PVB}} \\
        \addlinespace[2pt]

        BBA
        & Frozen
        & $29.11 \pm 2.33$
        & $0.3367 \pm 0.0034$
        & $100.00 \pm 0.00$
        & $99.90 \pm 0.15$
        & $99.90 \pm 0.15$ \\
        & CN
        & $72.08 \pm 12.90$
        & $\mathbf{0.3839 \pm 0.0174}$
        & $100.00 \pm 0.00$
        & $100.00 \pm 0.00$
        & $100.00 \pm 0.00$ \\
        & \method{}
        & $\mathbf{74.17 \pm 12.73}$
        & $0.3820 \pm 0.0200$
        & $100.00 \pm 0.00$
        & $100.00 \pm 0.00$
        & $100.00 \pm 0.00$ \\

        \addlinespace
        WW-domain
        & Frozen
        & $0.00 \pm 0.00$
        & $0.1347 \pm 0.0018$
        & $100.00 \pm 0.00$
        & $99.90 \pm 0.21$
        & $99.90 \pm 0.21$ \\
        & CN
        & $23.33 \pm 12.36$
        & $0.1878 \pm 0.0173$
        & $100.00 \pm 0.00$
        & $100.00 \pm 0.00$
        & $100.00 \pm 0.00$ \\
        & \method{}
        & $\mathbf{49.58 \pm 16.74}$
        & $\mathbf{0.2250 \pm 0.0215}$
        & $100.00 \pm 0.00$
        & $100.00 \pm 0.00$
        & $100.00 \pm 0.00$ \\

        \addlinespace
        NTL9
        & Frozen
        & $0.05 \pm 0.11$
        & $0.1327 \pm 0.0022$
        & $100.00 \pm 0.00$
        & $99.58 \pm 0.26$
        & $99.58 \pm 0.26$ \\
        & CN
        & $27.92 \pm 11.48$
        & $\mathbf{0.2212 \pm 0.0216}$
        & $100.00 \pm 0.00$
        & $99.58 \pm 0.85$
        & $99.58 \pm 0.85$ \\
        & \method{}
        & $\mathbf{35.00 \pm 14.05}$
        & $0.2053 \pm 0.0196$
        & $100.00 \pm 0.00$
        & $96.67 \pm 6.82$
        & $96.67 \pm 6.82$ \\

        \midrule
        \multicolumn{7}{@{}l}{\textbf{(b) ConfRover}} \\
        \addlinespace[2pt]

        BBA
        & Frozen
        & $14.58 \pm 1.53$
        & $0.4187 \pm 0.0055$
        & $34.95 \pm 1.93$
        & $98.02 \pm 0.59$
        & $34.32 \pm 1.87$ \\
        & CN
        & $38.75 \pm 10.28$
        & $\mathbf{0.4707 \pm 0.0199}$
        & $40.83 \pm 10.32$
        & $97.50 \pm 2.85$
        & $39.58 \pm 10.26$ \\
        & \method{}
        & $\mathbf{40.42 \pm 14.33}$
        & $0.4675 \pm 0.0227$
        & $42.50 \pm 14.48$
        & $100.00 \pm 0.00$
        & $42.50 \pm 14.48$ \\

        \addlinespace
        WW-domain
        & Frozen
        & --
        & --
        & $0.26 \pm 0.22$
        & $99.69 \pm 0.24$
        & $0.26 \pm 0.22$ \\
        & CN
        & --
        & --
        & $0.00 \pm 0.00$
        & $96.67 \pm 6.82$
        & $0.00 \pm 0.00$ \\
        & \method{}
        & --
        & --
        & $0.00 \pm 0.00$
        & $100.00 \pm 0.00$
        & $0.00 \pm 0.00$ \\

        \addlinespace
        NTL9
        & Frozen
        & --
        & --
        & $0.00 \pm 0.00$
        & $99.58 \pm 0.30$
        & $0.00 \pm 0.00$ \\
        & CN
        & --
        & --
        & $0.00 \pm 0.00$
        & $100.00 \pm 0.00$
        & $0.00 \pm 0.00$ \\
        & \method{}
        & --
        & --
        & $0.00 \pm 0.00$
        & $100.00 \pm 0.00$
        & $0.00 \pm 0.00$ \\

        \bottomrule
    \end{tabular}}
\end{table}

\paragraph{Results.}
Table~\ref{tab:folding_main} shows a consistent benefit of particle-based
conditioning over frozen rollout, with the benefit of pre-completion steering becoming most apparent when successful next-frame proposals are scarce. On PVB,
\method{} provides the clearest improvement over complete-frame selection
for WW-domain and a smaller but consistent gain for NTL9. BBA exhibits a
different regime: frozen rollout already reaches the prescribed target
with non-negligible frequency, and CN captures most of the remaining gain,
leaving little additional benefit for pre-completion intervention. This pattern is consistent with the inner clock acting primarily as a proposal-discovery mechanism, with its benefit depending on the difficulty of obtaining useful completed proposals.

The same distinction is visible on ConfRover BBA, whereas raw WW-domain
and NTL9 trajectories fail the coarse whole-path geometry gate and are
therefore not assigned target-reaching scores. 
Native-contact recovery $Q$, although
not optimized by the steering potential, generally improves over frozen
rollout, providing an independent indication of increased native-like
structural agreement. However, its improvement does not consistently track
the gain in TICA target attainment. This highlights a limitation inherent to
CV-based enhanced sampling: steering toward a selected collective variable
does not necessarily recover structural features that are not represented by
that variable. We therefore interpret these results as recovery of
target-directed, geometrically valid transition candidates rather than
evidence of complete native folding.

\par\begingroup
An extension to Trp-cage exhibits a pattern similar to BBA,
with complete-frame selection capturing most of the gain
over frozen rollout. Importantly, additional atomistic
evaluations show that \method{} maintains structural quality
broadly comparable to CN, without a systematic large
deterioration from decoder-level steering.
Target-conditioned structural distributions show no
consistent degradation relative to CN, and consecutive-frame
C$\alpha$ RMSD statistics are also broadly comparable
between the two methods
(Appendix~\ref{app:additional_folding}). 
\par\endgroup

\subsection{Cryptic-Pocket Opening}
\label{sec:pockets}

\paragraph{Setup and metrics.}
We evaluate cryptic-pocket opening with frozen PVB on PRMT5, PRMT6,
and SMARCA2, with ubiquitin as a negative control. Following
SLICE~\citep{bemelmans2026slice}, \method{} steers the separation of
predefined local intramolecular contacts surrounding each region of
interest, without conditioning on a target holo conformation.
Task-specific regions, contact sets, steering potentials, and generation
settings are provided in Appendix~\ref{app:pocket_setup}.

We report stable contact-open mass for trajectories whose steered
contacts remain at least 6.0\,\AA{} over the final two frames. We evaluate every generated frame
with fpocket~\citep{leguilloux2009fpocket}. 
For the three positive systems, the evaluation site corresponds to the
holo-ligand binding site. For ubiquitin, we use the steered contact region as the evaluation site.
We report path-max Druggability Score (DS)~\citep{schmidtke2010druggability}, defined as the
trajectory-weighted mean of each trajectory's maximum target-site DS
over trajectories with at least one target-site pocket detection,
together with the fraction of frames reaching DS$\geq0.5$ and
DS$\geq0.7$. We use the same whole-path
geometric-validity criteria as in the folding experiments
(Section~\ref{sec:folding}).

\FloatBarrier
\begin{table}[t]
    \centering
    \caption{
        Contact-program realization and independent target-site pocket
        evaluation. fpocket scores are not used for steering.
        Best results among the known cryptic-pocket systems are shown in bold.
    }
    \label{tab:pocket_main}

    \setlength{\tabcolsep}{5pt}
    \renewcommand{\arraystretch}{1.12}

    \fitbox{\begin{tabular}{@{}llcccc@{}}
        \toprule

        & & &
        \multicolumn{3}{c}{Target-site fpocket DS} \\
        \cmidrule{4-6}

        System
        & Method
        & \shortstack{Stable contact-open\\mass $\uparrow$}
        & \shortstack{$\geq0.5$ frames\\(\%) $\uparrow$}
        & \shortstack{$\geq0.7$ frames\\(\%) $\uparrow$}
        & \shortstack{Path-max\\DS $\uparrow$} \\

        \midrule

        PRMT5
        & Frozen
        & 0.000
        & 0.99
        & 0.67
        & 0.549 \\
        & CN
        & 0.219
        & 2.21
        & 1.91
        & 0.558 \\
        & \method{}
        & \textbf{0.829}
        & \textbf{3.17}
        & \textbf{2.43}
        & \textbf{0.610} \\

        \addlinespace
        PRMT6
        & Frozen
        & 0.094
        & 8.35
        & 5.58
        & 0.861 \\
        & CN
        & 0.617
        & \textbf{10.07}
        & \textbf{6.94}
        & 0.859 \\
        & \method{}
        & \textbf{0.753}
        & 8.42
        & 4.99
        & \textbf{0.876} \\

        \addlinespace
        SMARCA2
        & Frozen
        & 0.016
        & 2.86
        & 1.76
        & 0.634 \\
        & CN
        & 0.373
        & 4.60
        & 1.87
        & 0.607 \\
        & \method{}
        & \textbf{0.763}
        & \textbf{7.20}
        & \textbf{4.04}
        & \textbf{0.800} \\

        \addlinespace
        Ubiquitin
        & Frozen
        & 0.016
        & 0.23
        & 0.11
        & 0.289 \\
        & CN
        & 0.104
        & 0.09
        & 0.00
        & 0.312 \\
        & \method{}
        & 0.489
        & 0.26
        & 0.00
        & 0.320 \\

        \bottomrule
    \end{tabular}}
\end{table}

\paragraph{Results.}
Table~\ref{tab:pocket_main} reports contact-open success alongside
fpocket DS that are not used for steering.
Across all four systems, \method{} increases stable contact-opening over
complete-frame selection, showing that pre-completion steering improves
access to the requested local conformational transition. In the known
cryptic-pocket systems, the downstream pocket response is
protein-dependent: \method{} increases the occurrence of high-DS
target-site pockets over CN for PRMT5 and SMARCA2, whereas PRMT6 favors
CN despite stronger contact opening under \method{}. Because neither
fpocket scores nor holo-ligand geometry enters the steering objective,
this separation shows that improved control of the chosen CV does not
trivially determine pocket quality. 

The ubiquitin negative control tests whether \method{} simply drives
trajectories toward the prescribed steering objective irrespective of the
physical prior encoded by the frozen surrogate. Table~\ref{tab:pocket_main} shows
that high-DS target-site
pockets remain rare and no DS$\geq0.7$ frame is observed under CN or \method{}, consistent
with steering remaining constrained by the MD-derived transition prior
of the frozen surrogate rather than forcing arbitrary bias-satisfying
structures.

\paragraph{Mechanistic consistency.}
Beyond pocket scores, we further examine whether \method{} recovers
the sequential structural rearrangements reported by
SLICE~\citep{bemelmans2026slice}. SLICE identified a hierarchical
opening mechanism in PRMT6 in which H163--M373 separation is
followed by EE-loop displacement and L161 clearance.
In our setup, H163--M373 is included among the steering
contacts, but neither the temporal ordering nor the downstream
rearrangements are encoded in the steering objective. A representative \method{} trajectory recovers this reported progression
(Fig.~\ref{fig:prmt6_mechanism}), suggesting that \method{} does not merely
generate arbitrary bias-satisfying paths but can preserve mechanistic
transition structure learned from MD-derived trajectories.

\begingroup
\setlength{\intextsep}{6pt}

\begin{figure}[!htbp]
    \centering
    \includegraphics[
        width=\linewidth,
        trim=0 25 0 0,
        clip
    ]{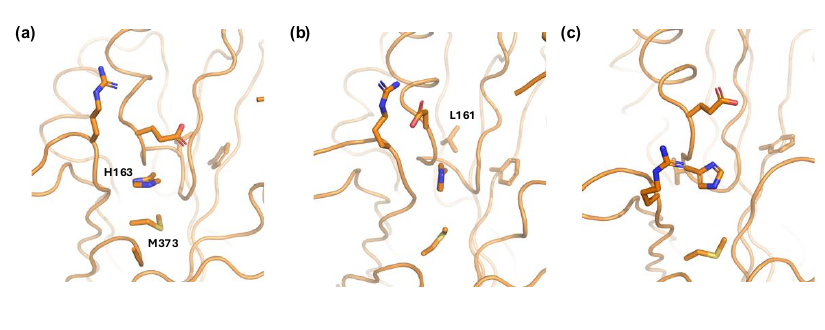}
    \caption{
        Representative structural snapshots from a PRMT6 pocket-opening
        trajectory generated by \method{}. (a) H163--M373 in contact.
        (b) Separation of H163--M373. (c) L161 vacates the pocket-facing region.
    }
    \label{fig:prmt6_mechanism}
    \vspace{-5pt}
\end{figure}

\endgroup

\FloatBarrier
\section{Limitations}
\label{sec:limitations}

\method{} remains constrained by both the frozen surrogate and the
user-specified steering potential. It cannot recover transitions that
are not practically accessible under the surrogate at a finite
sampling budget, and successful steering toward a chosen CV does not
guarantee recovery of structural features omitted from that CV.
Moreover, our whole-path validity criteria assess only coarse geometric
integrity rather than full atomistic physical validity, and the nominal
transition intervals of the surrogates should not be interpreted as
calibrated physical kinetics. We therefore view the generated paths as
target-directed transition candidates for downstream mechanistic
analysis, rather than estimates of unbiased pathway probabilities or
transition rates.

\section{Conclusion}
\label{sec:conclusion}
We introduced \method{}, a training-free framework for rare-event
steering of frozen iterative MD surrogates. By coupling pre-completion
particle search with trajectory-level weighting and resampling across
physical time, \method{} enables inference-time control without
retraining the underlying dynamics model. Across folding and
cryptic-pocket opening, the dual-clock construction improves access to
low-probability conformational transitions, particularly when useful
next-frame proposals are scarce. Importantly, \method{} does not simply
force arbitrary bias-driven structures: pocket responses remain
protein-dependent, the negative control does not automatically form a
high-DS cavity, and generated trajectories exhibit additional
rearrangements beyond the steered contacts. These results position
inference-time particle control as a practical route toward controllable
rare-transition sampling with pretrained MD surrogates.

\section*{Acknowledgments}

This work was partly supported by the KHIDI grant funded by the Korean government (MOHW) [No.RS-2025-02307233, No.RS-2026-25613012], the NRF or IITP grants funded by the Korean government (MSIT) [No.05-26-04-0094, No.RS-2026-25472075, No.RS-2025-02305581, No.RS-2025-25442338, and No.RS-2021-II211343], the ITIP grant funded by the Korean government (MOTIR) [No.RS-2026-25549946], the Research grant from SNU, and the Strategic Hub grant for International Research Collaboration of SNU.

Kyungsu Kim is affiliated with the School of Transdisciplinary Innovations, Department of Biomedical Science, Interdisciplinary Program in Artificial Intelligence (IPAI), Graduate School of AI, Interdisciplinary Program in Bioengineering, Medical Research Center, and AI Institute at Seoul National University; and the Institute of Convergence Medicine with Innovative Technology and the Healthcare AI Research Institute at Seoul National University Hospital.

\bibliographystyle{plainnat}
\bibliography{references}

\clearpage
\appendix

\addtocontents{toc}{\protect\setcounter{tocdepth}{2}}
\begingroup
\setcounter{tocdepth}{2}
\begin{center}
  {\LARGE\bfseries Appendix\par}
  \vspace{0.8em}
  {\Large\bfseries Contents\par}
\end{center}
\vspace{0.5em}
\makeatletter
\@starttoc{toc}
\makeatother
\endgroup
\clearpage

\section{Proper Weighting and Sequential Construction}
\label{app:proper_weighting}

\subsection{Guided One-Checkpoint Derivation}

Fix a physical step $t$ and parent context $c$, using the notation of
Section~\ref{sec:one_checkpoint}. For any bounded test function $f$,
we assume that the guided proposal covers the support of the base
decoder and that the segment likelihood ratios in
Eq.~\eqref{eq:guidance_correction} are evaluated exactly.

From Eqs.~\eqref{eq:one_checkpoint_zhat} and
\eqref{eq:final_selection}, averaging over the final selection $J$ gives
\begin{equation}    \mathbb E_J[\widehat Z_t f(X^{(J)})]
    =
    \left(\frac1M\sum_j u^{(j)}\right)
    \left(\frac1M\sum_i v^{(i)} f(X^{(i)})\right).
    \label{eq:app_selection_identity}
\end{equation}

Substituting
$u^{(j)}=\rho^{(j)}\phi^{(j)}$ and
$v^{(i)}=\bar\rho^{(i)}\psi_t(X^{(i)})/\phi^{(a_i)}$,
and using the unbiased-offspring property of systematic
resampling~\citep{douc2005resampling}, yields
\begin{equation}    \mathbb E[
        \widehat Z_t f(X^{(J)})
        \mid \{Y^{(i)},\rho^{(i)}\}_{i=1}^{M}
    ]
    =
    \frac1M\sum_{j=1}^{M}
    \rho^{(j)}\,
    \mathbb E[
        \bar\rho\,\psi_t(X)f(X)
        \mid Y=Y^{(j)}
    ].
\end{equation}
Here the checkpoint potential cancels between the resampling weight
and the endpoint correction.

Finally, averaging over the checkpoint particles gives
\begin{equation}    \mathbb E[\widehat Z_t f(X^{(J)})\mid c]
    =
    \int q(x\mid c)\psi_t(x)f(x)\,dx.
    \label{eq:app_proper_weighting}
\end{equation}
The proposal ratios $\rho$ and $\bar\rho$ cancel the guided transition
densities along the two decoder segments, recovering the base decoder
transition weighted by $\psi_t$.

\subsection{Multiple Checkpoints}

We now consider the fixed-checkpoint scheme in which every
intermediate checkpoint is followed by resampling.
At each checkpoint, $\phi^{(a_i)}$ is the stored potential inherited
from the preceding checkpoint, $\widehat X^{(i)}$ is the current
predicted-clean frame, and $\rho^{(i)}$ is the likelihood ratio
accumulated over the intervening decoder segment. Update
\begin{equation}    u^{(i)}
    =
    \rho^{(i)}
    \frac{\psi_t(\widehat X^{(i)})}{\phi^{(a_i)}},
    \qquad
    \widehat Z_t
    \leftarrow
    \widehat Z_t
    \left(\frac1M\sum_{i=1}^{M}u^{(i)}\right).
    \label{eq:app_sequential_inner}
\end{equation}
Initially, $\widehat Z_t=1$ and the potential denominator is one.
After weighting, resample according to $u^{(i)}$, copying each selected
decoder state and its current potential with the same ancestor
indices. Reset the segment likelihood ratio to one and continue
with independent noise.

At completion, use $v^{(i)}$ from
Eq.~\eqref{eq:endpoint_correction}, multiply $\widehat Z_t$ by
\[
    \frac1M\sum_i v^{(i)},
\]
and select $J$ according to Eq.~\eqref{eq:final_selection}.
The incoming weights are uniform after each resampling, giving
the product-of-means estimator. Applying the one-checkpoint
argument successively cancels the intermediate potentials and
establishes Eq.~\eqref{eq:app_proper_weighting} for the complete
inner sampler.

\subsection{Outer Coupling and Complete Nested}

Equation~\eqref{eq:app_proper_weighting} allows the inner output to
enter the outer particle system with incremental weight
\begin{equation}    G_t
    =
    \frac{\widehat Z_t}
    {\psi_{t-1}(x_{t-1})}.
    \label{eq:app_outer_weight}
\end{equation}
This is the Feynman--Kac update associated with the sequential target
in Eq.~\eqref{eq:intermediate_target}.

When guidance and intermediate resampling are disabled, the inner
sampler reduces to Complete Nested:
\begin{equation}    \begin{aligned}        X^{(i)} &\sim q(\cdot\mid c)
        \quad\text{independently},\qquad i=1,\ldots,M,
        \\
        \widehat Z_t
        &=
        \frac1M\sum_i\psi_t(X^{(i)}),
        \qquad
        \Pr(J=i)
        =
        \frac{\psi_t(X^{(i)})}{\sum_j\psi_t(X^{(j)})}.
    \end{aligned}
    \label{eq:app_complete_nested}
\end{equation}

\par\begingroup
\section{Backbone-Specific Guidance}
\label{app:backbones}

\subsection{Gaussian Proposal Correction}

For one stochastic update, suppress the physical and decoder indices.
Let the base and guided Gaussian proposals have means $\mu$ and
$\mu+\delta$, respectively, and the same covariance $\sigma^2 I$.
For the actual guided draw
\begin{equation}    y'=\mu+\delta+\sigma\epsilon,
    \qquad \epsilon\sim\mathcal N(0,I),
\end{equation}
the exact discrete-step correction is
\begin{equation}    \log\frac{p(y')}{g(y')}
    =
    -\epsilon^\top\frac{\delta}{\sigma}
    -\frac12\left\|\frac{\delta}{\sigma}\right\|^2.
    \label{eq:app_gaussian_ratio}
\end{equation}
The mean shift and noise scale are those actually used by the
numerical update. Contributions are summed over the coordinates
of each candidate, not averaged over atoms or combined across
different particles.

For centered translation updates, the correction is evaluated
on the zero-mean translation subspace using the actual
centered Gaussian noise and mean shift.
The noise sign follows the native stochastic update.
This gives a likelihood ratio on
the augmented decoder trajectory without evaluating a marginal
next-frame density. Segment corrections in
Eq.~\eqref{eq:guidance_correction} are accumulated by summing
these log ratios. Deterministic terminal operations are unchanged
and receive no guidance.

\subsection{PVB}

PVB conditions its stochastic bridge on an encoder-generated latent
$z$~\citep{yu2026pvb}. At decoder step $\ell$, let
$s=s_\ell\in[0,1]$ denote the bridge time and $y$ the current
bridge coordinates (the coordinate component of $Y_{t,\ell}$).
Given the native drift $b(s,z,y)$, the predicted endpoint is
\begin{equation}    \widehat X(y,z,s)=y+(1-s)b(s,z,y).
    \label{eq:pvb_endpoint}
\end{equation}
For an internal step of size $h$, guidance changes the drift as
\begin{equation}    y'
    =
    y+h\left[
        b(s,z,y)
        +\eta\sigma_s^2
        \nabla_y\log\psi_t\bigl(\widehat X(y,z,s)\bigr)
    \right]
    +\sigma_s\sqrt h\,\epsilon.
    \label{eq:app_pvb_guidance}
\end{equation}
where $\sigma_s$ is the native diffusion amplitude and $\eta$
is the guidance strength, distinct from the potential coefficient
$a$. The encoded latent is held fixed during each continuation.
Guidance gradients are computed with respect
to the current bridge coordinates $y$, differentiating
through the predicted endpoint while treating $z$ as fixed.

Inner resampling copies the current bridge coordinates, encoded
latent, and all associated decoder state. The final deterministic
update is retained without guidance. For Eq.~\eqref{eq:app_gaussian_ratio}, the corresponding
Gaussian mean shift and noise standard deviation are
\begin{equation}    \delta
    = h\eta\sigma_s^2
      \nabla_y\log\psi_t(\widehat X),
    \qquad
    \sigma=\sigma_s\sqrt h.
\end{equation}

\subsection{ConfRover}

ConfRover uses temporal conditioning and a residue-level
$\mathrm{SE}(3)$ diffusion decoder~\citep{shen2025confrover}.
We use translation-only guidance: the predicted-clean atomic
structure supplies the potential gradient with respect to the
current residue translations, while the native rotation update
and its stochastic noise are retained.

Let $y$ denote translations in angstroms and
$\widetilde y=\kappa y$ the decoder's scaled coordinates.
The guided translation score is

\begin{equation}    \mathbf s^{\,g}
    =
    \mathbf s
    +\frac{\eta}{\kappa}
    \operatorname{center}\left(
        \nabla_y\log\psi_t(\widehat X)
    \right),
    \label{eq:app_confrover_guidance}
\end{equation}
Here $\mathbf s$ is the native score in scaled coordinates,
and $\operatorname{center}$ removes the mean translation
gradient over valid residues while masking padded residues.
Let $\mu$ and $\mu^g$ denote the Gaussian means obtained
from the native reverse-SDE update using $\mathbf s$ and
$\mathbf s^g$, respectively. The resulting mean shift
$\delta=\mu^g-\mu$ is used in Eq.~\eqref{eq:app_gaussian_ratio},
together with the actual centered noise and noise scale
in scaled coordinates.

Inner resampling copies translations, rotations, and the
decoder state required for continuation. Outer resampling
preserves the selected trajectory history, from which
temporal conditioning is recomputed.
\par\endgroup

\section{Experimental Settings and Evaluation}
\label{app:evaluation}

\subsection{Sampling and Statistical Conventions}
\label{app:sampling_conventions}

All backbone parameters remain frozen. For fixed-decoder-budget
comparisons, Frozen uses $(K,M)=(64,1)$, whereas CN and \method{} use
$(K,M)=(8,8)$. Frozen performs unconditioned rollout. CN samples
completed next-frame candidates from the base decoder and applies the
same outer weighting scheme as \method{}, but without guidance or
intermediate resampling.

For \method{}, inner particles are resampled at 50\% and 75\% decoder
completion. Outer systematic resampling is triggered when
$\ESS=(\sum_k (\bar W_k)^2)^{-1}\leq K/2$, where $\bar W_k$ denotes the
normalized outer weight. Weighted quantities use the population before
final outer resampling. Reported confidence intervals are t-based 95\%
intervals over run-level summaries.

Primary evaluation uses raw generated coordinates without structural
minimization or repair. A trajectory satisfies whole-path geometric
validity only if every saved frame, including the starting frame,
satisfies (i) all non-adjacent C$\alpha$ distances
$\geq1.0$\,\AA{} and (ii) all adjacent C$\alpha$ distances
$\leq5.50$\,\AA{}. Joint validity requires both conditions throughout
the trajectory. These criteria assess coarse geometric integrity rather
than full atomistic physical validity.

\subsection{Protein-Folding Configuration and Evaluation}
\label{app:folding_setup}

All protein-folding results in Table~\ref{tab:folding_main} are computed
from 30 independent random-seed runs for each protein--backbone--method
combination, with reported means and 95\% confidence intervals computed
over run-level summaries.

For each protein, we use a fixed two-dimensional TICA transform and
folded reference defined before generation. BBA uses backbone-torsion
sine/cosine features from the TPS-DPS evaluation
setup~\citep{seong2025tpsdps}, whereas WW-domain and NTL9 use pairwise
C$\alpha$ distances. 
The steering potential is given by
Eq.~\eqref{eq:folding_reward}, with $d_0=d(x_0)$. 
A valid hit requires the protein-specific endpoint criterion in
Table~\ref{tab:app_folding_targets} together with whole-path geometric
validity. Within each run, the valid-hit rate is the unweighted
fraction of returned trajectories satisfying both criteria.
Reported valid-hit rates are the means of these fractions across
the 30 runs, with equal weighting across runs.
In contrast, Appendix~\ref{app:structural_distributions} reports
terminal-weighted target-region mass without geometric-validity
filtering.

Native-contact fractions are commonly used to quantify folding
progress~\citep{best2013native}. We use a hard residue-level recovery
metric, with a $1.2\times$ native-distance contact criterion following
structure-based folding analyses~\citep{whitford2009allatom}. For a
conformation $x$, let
\begin{equation}    d_{ij}(x)
    =
    \min_{a\in H_i,\,b\in H_j}
    \left\|
        \mathbf r_a(x)-\mathbf r_b(x)
    \right\|_2,
\end{equation}
where $H_i$ denotes the set of non-hydrogen atoms present in residue
$i$. Given the folded reference $x^\star$, the native-contact set is
\begin{equation}    \mathcal C_{\mathrm{nat}}
    =
    \left\{
        (i,j):
        j-i\geq3,\;
        d_{ij}(x^\star)<4.5\,\text{\AA}
    \right\}.
\end{equation}
We then compute
\begin{equation}    Q(x)
    =
    \frac{1}{|\mathcal C_{\mathrm{nat}}|}
    \sum_{(i,j)\in\mathcal C_{\mathrm{nat}}}
    \ind\!\left[
        d_{ij}(x)
        \leq
        1.2\,d_{ij}(x^\star)
    \right].
    \label{eq:native_contact_q}
\end{equation}
For CN and \method{}, the run-level value is the final
trajectory-weighted average of $Q(x_T)$; Frozen uses uniform trajectory
weights.

\FloatBarrier
\begin{table}[ht]
    \centering
    \caption{Protein-folding target definitions.}
    \label{tab:app_folding_targets}

    \begin{tabularx}{\linewidth}{@{}lXl@{}}
        \toprule
        Protein & TICA features & Endpoint hit criterion \\
        \midrule
        BBA
        & Backbone torsion sine/cosine
        & $d(x_T)<0.75$ \\
        WW-domain
        & Pairwise C$\alpha$ distances
        & $d(x_T)/d_0\leq0.60$ \\
        NTL9
        & Pairwise C$\alpha$ distances
        & $d(x_T)/d_0\leq0.60$ \\
        \bottomrule
    \end{tabularx}
\end{table}

\paragraph{PVB.}
PVB uses 20 reverse updates with a nominal transition lag of
100\,ps. BBA uses $T=96$ and $a=16$, whereas WW-domain and NTL9 use
$T=320$ and $a=32$. \method{} uses guidance strength $\eta=4$ on
updates 11--19; the final deterministic update is unguided.

\paragraph{ConfRover.}
ConfRover uses a 200-step reverse SDE with $t_{\min}=0.01$.
Its temporal stride is 128 over 10\,ps frames, corresponding to a
nominal 1.28\,ns transition interval. BBA uses $T=48$ and $a=16$,
whereas WW-domain and NTL9 use $T=128$ and $a=32$. \method{} applies
translation-only guidance with $\eta=1$ on updates 101--199, leaving the final update unguided. The nominal transition
intervals of both backbones are model conditioning times and are not
interpreted as calibrated folding kinetics.

\subsection{Cryptic-Pocket Configuration and Evaluation}
\label{app:pocket_setup}

We adopt the local-contact CV principle of
SLICE~\citep{bemelmans2026slice}, with protein regions and steering
contacts fixed before generation. Table~\ref{tab:app_pocket_setup} lists the starting structures,
evaluation references, regions, and steering contacts.

\paragraph{Steering potential.}
For a fixed contact set $\mathcal C$, we use
\begin{equation}    \log\psi_t(x_t)
    =
    -\frac{a}{|\mathcal C|}
    \sum_{(i,j)\in\mathcal C}
    \frac{1}{
        1+\left(
            \frac{d^{\mathrm{SC}}_{ij}(x_t)}
                 {4.5\,\text{\AA}}
        \right)^6
    },
    \label{eq:pocket_reward}
\end{equation}
where $d^{\mathrm{SC}}_{ij}$ is the distance between side-chain
heavy-atom centers of mass; glycine uses C$\alpha$. Holo structures,
ligand coordinates, and fpocket scores are used only for evaluation
and do not enter the steering potential.

\FloatBarrier
\begin{table}[ht]
    \centering
    \caption{Cryptic-pocket systems and fixed steering contacts.}
    \label{tab:app_pocket_setup}

    \setlength{\tabcolsep}{4pt}
    \begin{tabularx}{\linewidth}{@{}lXllX@{}}
        \toprule
        System
        & Starting structure
        & \shortstack{Evaluation reference\\(PDB / ligand)}
        & Region
        & Steering contacts \\
        \midrule

        PRMT5
        & 7KIC chain A (294--637), ligand removed
        & 6UXY / QKY
        & 435--445
        & L437--Y468, F440--S470, D442--R604 \\

        PRMT6
        & AF-Q96LA8-F1 v4 (53--375)
        & 6W6D / T9A
        & 155--165
        & G160--A321, L161--F292, H163--M373 \\

        SMARCA2
        & AF-P51531-F1 v6 (705--955)
        & 6EG3 / J7G
        & 852--860
        & G853--L878, H854--Q885, M856--T864, K857--E890 \\

        Ubiquitin
        & 2LJ5 model 1, chain A (1--76)
        & --
        & 17--23
        & I3--V17, D21--N25 \\

        \bottomrule
    \end{tabularx}
\end{table}

\paragraph{Generation settings.}
Cryptic-pocket experiments use frozen PVB with $T=96$, $a=16$,
$\eta=4$, and a nominal 100\,ps transition lag. The decoder uses
20 reverse updates, with guidance on updates 11--19 and
inner resampling at 50\% and 75\% completion.

\paragraph{Pocket matching and metrics.}
We run fpocket v4.2.3~\citep{leguilloux2009fpocket} on every generated frame. For PRMT5, PRMT6,
and SMARCA2, the holo ligand defines the target-site marker after
rigid alignment of the holo and starting structures. For ubiquitin,
the marker is defined by the starting side-chain heavy atoms of
I3, V17, D21, and N25.

A pocket is matched to the target site when at least 50\% of marker
atoms lie within 4\,\AA{} of a pocket alpha-sphere center and at least
three alpha-sphere centers lie within 4\,\AA{} of a marker atom.
When multiple pockets satisfy these conditions, they are ranked by
marker coverage, number of nearby alpha spheres, and mean distance,
in that order; DS is not used for matching.

A steering contact is considered open when
$d^{\mathrm{SC}}_{ij}\geq6.0$\,\AA{}. Stable contact-open mass is the
normalized trajectory-weight mass assigned to whole-path-valid
trajectories for which all steering contacts remain open over the
final two frames. The DS$\geq0.5$ and DS$\geq0.7$ metrics report the
fraction of generated frames with a matched
target-site pocket exceeding the respective threshold;
frames without a matched pocket count as non-hits. Path-max DS is the maximum matched target-site DS attained
along each trajectory, averaged using final trajectory weights
renormalized over trajectories with at least one target-site detection.

\par\begingroup
\section{Folding Benchmarks and Structural Diagnostics}
\label{app:additional_folding}

We extend the folding evaluation with Trp-cage and further
characterize the structural properties of generated trajectories.
The structural analyses use the BBA, WW-domain, and NTL9
evaluation sets from the main experiments, with 30 runs per
backbone--protein--method setting. Evaluation populations and
weighting conventions are specified in the respective subsections.

\subsection{Trp-cage Folding Benchmark}
\label{app:trpcage}

\paragraph{Experimental setup.}
We evaluate Trp-cage using the frozen PVB backbone with
a trajectory horizon of $T=48$, corresponding to a nominal
4.8\,ns trajectory.
We perform 30 random-seed runs per method.
We use the pretrained TICA model from the public TPS-DPS
benchmark~\citep{seong2025tpsdps}, without refitting it.
The TICA input consists of 76 backbone torsion sine/cosine
features derived from $\phi$ and $\psi$ angles, and the first
two TICA components define the steering coordinates.
The steering potential follows Eq.~\eqref{eq:folding_reward},
with $a=16$. All other sampling and guidance settings
follow the PVB configuration in
Appendices~\ref{app:sampling_conventions}
and~\ref{app:folding_setup}. A valid hit requires $d(x_T)/d(x_0)\leq 0.20$
and whole-path geometric validity.

\paragraph{Results.}
Table~\ref{tab:app_trpcage} summarizes the Trp-cage results.
Both CN and \method{} improve valid-hit rates over Frozen,
while \method{} provides no additional improvement over CN
in this setting.

\begin{table}[!htbp]
    \centering
    \caption{
        Trp-cage folding-directed generation.
        Values are run-level means $\pm$ 95\% CI half-widths
        over 30 random-seed runs.
        Valid hits include whole-path geometric validity.
    }
    \label{tab:app_trpcage}

    \setlength{\tabcolsep}{8pt}
    \fitbox{\begin{tabular}{@{}lccc@{}}
        \toprule
        Metric & Frozen & CN & \method{} \\
        \midrule
        Valid hit (\%)
        & $14.84 \pm 1.75$
        & $40.42 \pm 8.98$
        & $40.42 \pm 9.70$ \\
        \bottomrule
    \end{tabular}}
\end{table}

\subsection{Atomistic Structural Quality and Restrained Relaxation}
\label{app:atomistic_quality}

\paragraph{Evaluation protocol.}
We evaluated Ramachandran statistics over 2.51 million
raw path-frames, without filtering by target attainment
or geometric validity.
For rotamer, clashscore, and relaxation analyses, we
selected 64 time-stratified snapshots per run
(34,560 in total) across eight time segments.
Frozen contributed one snapshot per trajectory,
whereas CN and \method{} contributed one snapshot
per segment from each of eight trajectories.
Snapshot statistics account for segment lengths and
are averaged equally across runs, without using
terminal particle weights.

\paragraph{Structural quality metrics.}
We evaluated Ramachandran and rotamer outliers using
MolProbity/cctbx criteria~\citep{williams2018molprobity}.
Ramachandran analysis includes all defined internal-residue
$\phi/\psi$ pairs. Rotamer outliers are defined by Top8000
probabilities below 0.003, and clashscore counts serious
steric overlaps ($\geq 0.4$\,\AA{}) per 1,000 atoms after
hydrogen placement.

\begin{table}[ht]
    \centering
    \caption{
        Raw atomistic structural quality.
        Ramachandran statistics use all raw frames, whereas
        rotamer and clashscore measurements use time-stratified
        snapshots. Values are run-level means over 30 runs.
    }
    \label{tab:app_raw_quality}

    \setlength{\tabcolsep}{5pt}
    \renewcommand{\arraystretch}{1.12}
    \fitbox{\begin{tabular}{@{}llccc@{}}
        \toprule
        Protein & Method
        & \shortstack{Ramachandran\\outlier (\%)}
        & \shortstack{Rotamer\\outlier (\%)}
        & Clashscore \\
        \midrule
        \multicolumn{5}{@{}l}{\textbf{PVB}} \\
        BBA & Frozen & 14.49 & 22.70 & 26.28 \\
            & CN & 13.59 & 21.70 & 25.65 \\
            & \method{} & 13.83 & 22.12 & 25.28 \\
        \addlinespace[2pt]
        WW-domain & Frozen & 21.85 & 17.79 & 34.76 \\
                  & CN & 28.16 & 20.40 & 35.89 \\
                  & \method{} & 30.10 & 22.02 & 35.71 \\
        \addlinespace[2pt]
        NTL9 & Frozen & 32.40 & 29.96 & 37.41 \\
             & CN & 32.30 & 29.86 & 36.65 \\
             & \method{} & 32.71 & 29.95 & 37.86 \\
        \midrule
        \multicolumn{5}{@{}l}{\textbf{ConfRover}} \\
        BBA & Frozen & 13.71 & 2.76 & 163.40 \\
            & CN & 13.69 & 2.71 & 142.62 \\
            & \method{} & 12.93 & 2.46 & 141.05 \\
        \addlinespace[2pt]
        WW-domain & Frozen & 17.34 & 4.87 & 250.51 \\
                  & CN & 16.28 & 5.21 & 274.46 \\
                  & \method{} & 16.46 & 5.28 & 267.43 \\
        \addlinespace[2pt]
        NTL9 & Frozen & 18.50 & 7.77 & 295.34 \\
             & CN & 18.58 & 6.54 & 308.82 \\
             & \method{} & 19.54 & 7.09 & 312.66 \\
        \bottomrule
    \end{tabular}}
\end{table}

\paragraph{Restrained relaxation.}
We applied OpenFold's \texttt{AmberRelaxation}
~\citep{ahdritz2024openfold} with Amber99SB and
heavy-atom positional restraints (stiffness
10\,kcal\,mol$^{-1}$\,\AA$^{-2}$), allowing up to
20 outer iterations. Each sampled structure was relaxed
independently, and structural quality was evaluated
before and after relaxation.
We measure structural displacement using Kabsch-aligned
C$\alpha$ RMSD between raw and relaxed coordinates.
The relaxed structures are used only for this analysis
and do not affect trajectory generation or the main results.

\begin{table}[ht]
    \centering
    \caption{
        Structural quality before and after restrained relaxation
        on matched snapshots.
        Arrows denote raw $\rightarrow$ relaxed values.
        C$\alpha$ RMSD measures mean relaxation-induced displacement.
    }
    \label{tab:app_relaxed_quality}

    \setlength{\tabcolsep}{3pt}
    \renewcommand{\arraystretch}{1.12}
    \fitbox{\begin{tabular}{@{}llcccc@{}}
        \toprule
        Protein & Method & \shortstack{Ramachandran\\outlier (\%)}
        & \shortstack{Rotamer\\outlier (\%)} & Clashscore
        & \shortstack{C$\alpha$ RMSD\\(\AA)} \\
        \midrule
        \multicolumn{6}{@{}l}{\textbf{PVB}} \\
        BBA & Frozen & $14.24 \rightarrow 11.60$ & $22.70 \rightarrow 16.56$ & $26.28 \rightarrow 2.11$ & 0.162 \\
         & CN & $13.68 \rightarrow 11.25$ & $21.70 \rightarrow 16.03$ & $25.65 \rightarrow 2.07$ & 0.160 \\
         & \method{} & $13.88 \rightarrow 11.30$ & $22.12 \rightarrow 16.04$ & $25.28 \rightarrow 1.98$ & 0.161 \\
        \addlinespace[2pt]
        WW-domain & Frozen & $21.72 \rightarrow 19.40$ & $17.79 \rightarrow 12.78$ & $34.76 \rightarrow 3.38$ & 0.158 \\
         & CN & $27.85 \rightarrow 25.21$ & $20.40 \rightarrow 15.29$ & $35.89 \rightarrow 3.52$ & 0.163 \\
         & \method{} & $30.13 \rightarrow 27.15$ & $22.02 \rightarrow 16.62$ & $35.71 \rightarrow 3.36$ & 0.164 \\
        \addlinespace[2pt]
        NTL9 & Frozen & $31.90 \rightarrow 28.84$ & $29.96 \rightarrow 23.64$ & $37.41 \rightarrow 4.15$ & 0.172 \\
         & CN & $32.51 \rightarrow 29.25$ & $29.86 \rightarrow 23.72$ & $36.65 \rightarrow 4.16$ & 0.175 \\
         & \method{} & $32.63 \rightarrow 29.39$ & $29.95 \rightarrow 24.04$ & $37.86 \rightarrow 4.24$ & 0.173 \\
        \midrule
        \multicolumn{6}{@{}l}{\textbf{ConfRover}} \\
        BBA & Frozen & $14.00 \rightarrow 5.69$ & $2.76 \rightarrow 6.34$ & $163.40 \rightarrow 24.55$ & 0.612 \\
         & CN & $13.51 \rightarrow 4.45$ & $2.71 \rightarrow 5.22$ & $142.62 \rightarrow 20.12$ & 0.541 \\
         & \method{} & $13.04 \rightarrow 4.27$ & $2.46 \rightarrow 5.12$ & $141.05 \rightarrow 19.67$ & 0.557 \\
        \addlinespace[2pt]
        WW-domain & Frozen & $17.26 \rightarrow 11.79$ & $4.87 \rightarrow 10.47$ & $250.51 \rightarrow 41.69$ & 1.092 \\
         & CN & $16.22 \rightarrow 11.69$ & $5.21 \rightarrow 12.00$ & $274.46 \rightarrow 45.81$ & 1.404 \\
         & \method{} & $16.33 \rightarrow 11.24$ & $5.28 \rightarrow 11.56$ & $267.43 \rightarrow 44.00$ & 1.350 \\
        \addlinespace[2pt]
        NTL9 & Frozen & $18.51 \rightarrow 15.58$ & $7.77 \rightarrow 15.94$ & $295.34 \rightarrow 28.97$ & 1.908 \\
         & CN & $18.23 \rightarrow 16.43$ & $6.54 \rightarrow 16.88$ & $308.82 \rightarrow 33.29$ & 2.000 \\
         & \method{} & $19.74 \rightarrow 16.12$ & $7.09 \rightarrow 17.13$ & $312.66 \rightarrow 32.16$ & 1.963 \\
        \bottomrule
    \end{tabular}}
\end{table}

\paragraph{Results.}
Table~\ref{tab:app_raw_quality} shows that \method{} exhibits
raw atomistic quality broadly comparable to CN, without a
systematic large deterioration from decoder-level steering.
For example, on PVB WW-domain, Ramachandran outliers increase
from 28.16\% to 30.10\%, while clashscores remain similar
(35.89 vs.\ 35.71). The corresponding Ramachandran distributions are shown in
Figs.~\ref{fig:app_rama_bba}--\ref{fig:app_rama_ntl9}.

\begin{figure}[!htbp]
    \centering
    \includegraphics[width=\linewidth]{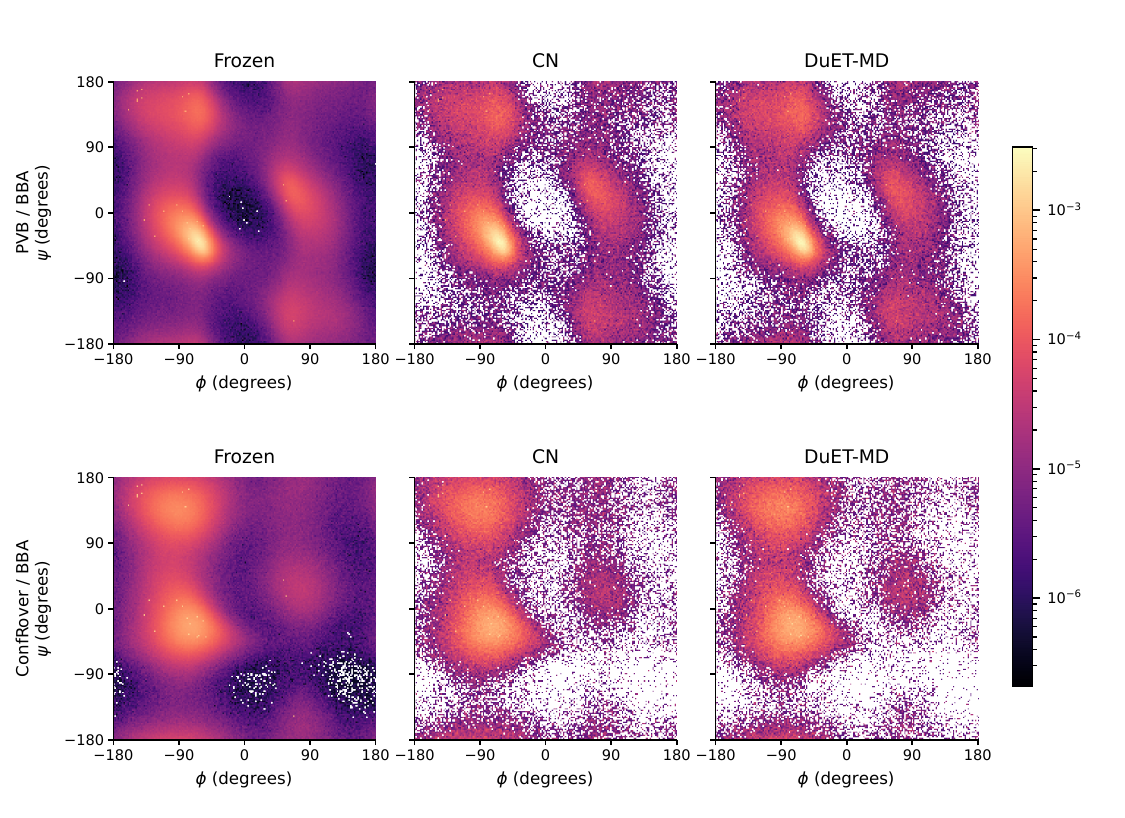}
    \caption{
        Ramachandran ($\phi$, $\psi$) distributions
        for BBA (PVB and ConfRover). White bins indicate zero observed counts.
    }
    \label{fig:app_rama_bba}
\end{figure}

\begin{figure}[!htbp]
    \centering
    \includegraphics[width=\linewidth]{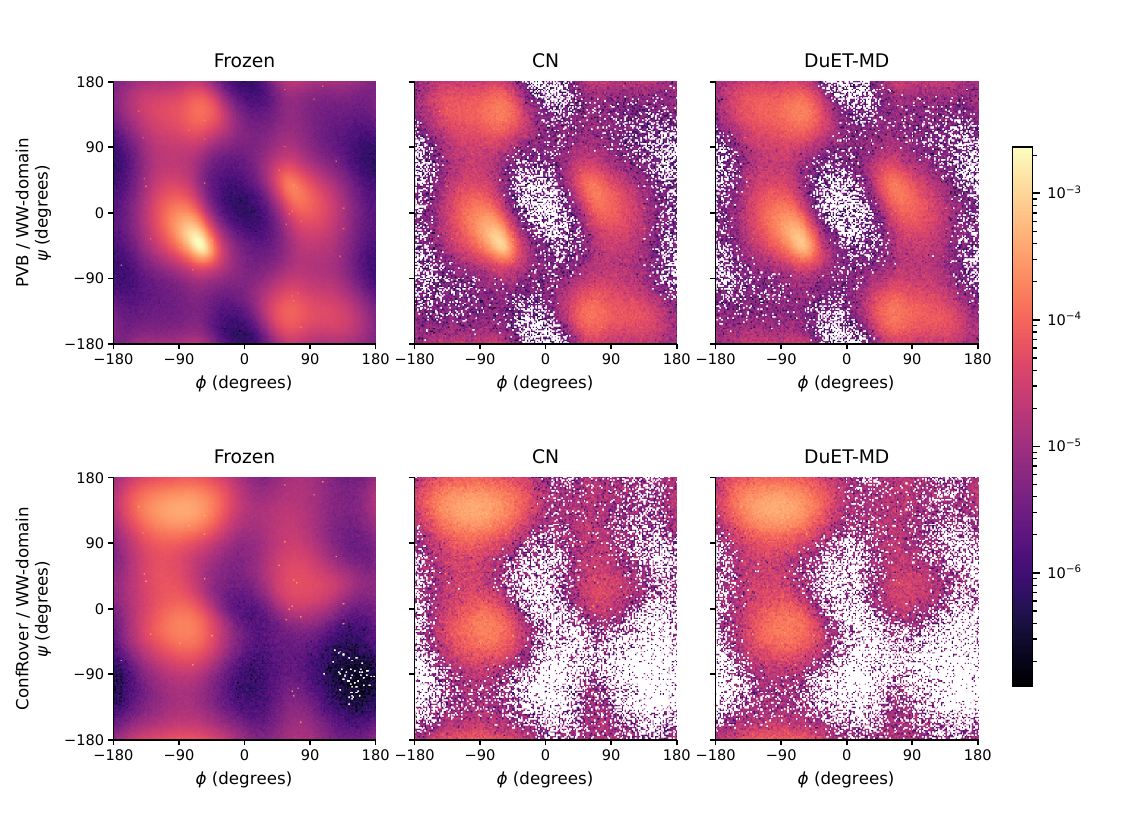}
    \caption{
        Ramachandran ($\phi$, $\psi$) distributions
        for WW-domain (PVB and ConfRover). White bins indicate zero observed counts.
    }
    \label{fig:app_rama_ww}
\end{figure}

\begin{figure}[!htbp]
    \centering
    \includegraphics[width=\linewidth]{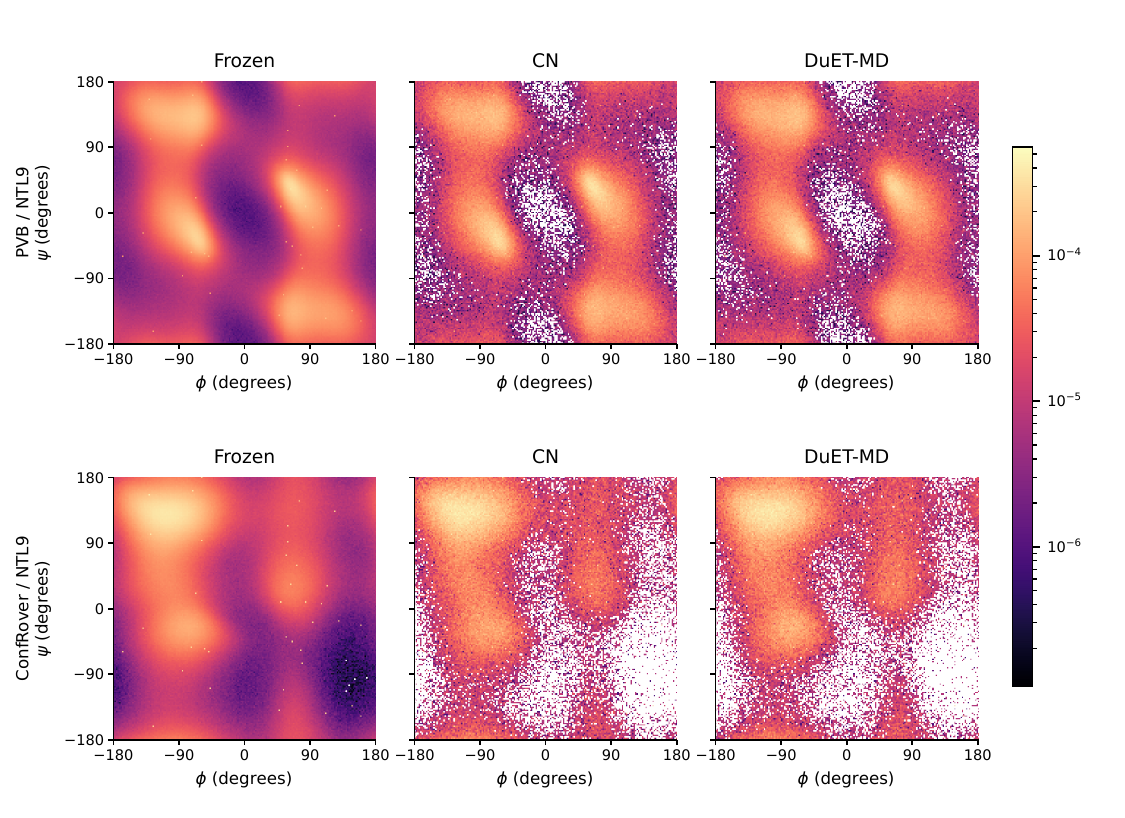}
    \caption{
        Ramachandran ($\phi$, $\psi$) distributions
        for NTL9 (PVB and ConfRover). White bins indicate zero observed counts.
    }
    \label{fig:app_rama_ntl9}
\end{figure}

\FloatBarrier

Table~\ref{tab:app_relaxed_quality} reports the changes induced
by restrained relaxation.
Restrained relaxation reduces steric clashes and
Ramachandran outliers. For \method{}, the resulting
C$\alpha$ displacement is 0.16--0.17\,\AA{} on PVB
and 0.56--1.96\,\AA{} on ConfRover.
While these results support local structural plausibility,
they should not be taken as a guarantee of physically
accurate transition pathways.

\subsection{Structural Distributions and Endpoint Diversity}
\label{app:structural_distributions}

\paragraph{Evaluation protocol.}
We evaluate C$\alpha$-based radius of gyration ($R_g$) and
DSSP-based secondary-structure content~\citep{kabsch1983dssp},
including helix, strand, and their combined fraction (H+E).
We compare raw generated endpoints with reference MD
conformations conditioned on the same target TICA region,
using the criteria in Table~\ref{tab:app_folding_targets}.
No geometric-validity filtering is applied.

To account for nonuniform reference-MD sampling, each MD
frame is weighted by $\pi_c/n_c$, where $\pi_c$ is the
stationary probability of its MSM state and $n_c$ is the
number of sampled frames in that state.
Generated endpoints use normalized terminal particle weights,
with equal weighting across the 30 runs before conditioning.
Target-region mass is computed by summing the normalized
weights of target-reaching endpoints within each run and
then averaging these sums across runs. This quantity is computed without geometric-validity filtering
and before renormalization within the target region.

For the conditional distribution comparisons, the weights
of generated endpoints and reference MD are separately
renormalized within the target region.
We quantify distributional agreement using base-2
Jensen--Shannon divergence (JSD) between normalized
histograms with consistent binning across methods and
reference MD. Lower JSD indicates better agreement.

\begin{table}[ht]
    \centering
    \caption{
        Target-conditioned structural-distribution agreement
        with MSM-reweighted reference MD.
        JSD is computed from raw endpoints.
        Target mass denotes terminal-weighted probability
        within the target TICA region.
    }
    \label{tab:app_conditioned_jsd}

    \setlength{\tabcolsep}{4pt}
    \renewcommand{\arraystretch}{1.1}
    
    \fitbox{\begin{tabular}{@{}llcccc@{}}
        \toprule
        \multirow{2}{*}{Protein}
        & \multirow{2}{*}{Method}
        & \multicolumn{3}{c}{JSD $\downarrow$}
        & \multirow{2}{*}{\shortstack{Target mass\\(\%)}} \\
        \cmidrule(lr){3-5}
        & & $R_g$ & H+E & Strand & \\
        \midrule

        \multicolumn{6}{@{}l}{\textbf{PVB}} \\
        BBA       & CN         & 0.103 & 0.098 & 0.071 & 77.1 \\
                  & \method{} & 0.098 & 0.093 & 0.066 & 74.9 \\
        WW-domain & CN         & 0.711 & 0.804 & 0.938 & 23.2 \\
                  & \method{} & 0.705 & 0.866 & 0.915 & 49.0 \\
        NTL9      & CN         & 0.193 & 0.639 & 0.792 & 26.8 \\
                  & \method{} & 0.136 & 0.585 & 0.806 & 33.9 \\
        \midrule
        \multicolumn{6}{@{}l}{\textbf{ConfRover}} \\
        BBA       & CN         & 0.139 & 0.079 & 0.049 & 97.0 \\
                  & \method{} & 0.119 & 0.103 & 0.054 & 93.5 \\
        WW-domain & CN         & 0.382 & 0.602 & 0.651 & 90.6 \\
                  & \method{} & 0.389 & 0.508 & 0.524 & 81.5 \\
        NTL9      & CN         & 0.706 & 0.457 & 0.217 & 33.7 \\
                  & \method{} & 0.513 & 0.229 & 0.242 & 37.5 \\
        \bottomrule
    \end{tabular}}
\end{table}

\paragraph{Results.} As shown in Table~\ref{tab:app_conditioned_jsd},
the JSD results vary across proteins and structural
observables, with neither CN nor \method{} consistently
yielding lower values across all comparisons. The corresponding distributions are shown in
Figs.~\ref{fig:app_rg_distributions}
and~\ref{fig:app_ss_distributions}.

\begin{figure}[ht]
    \centering
    \includegraphics[width=\linewidth]{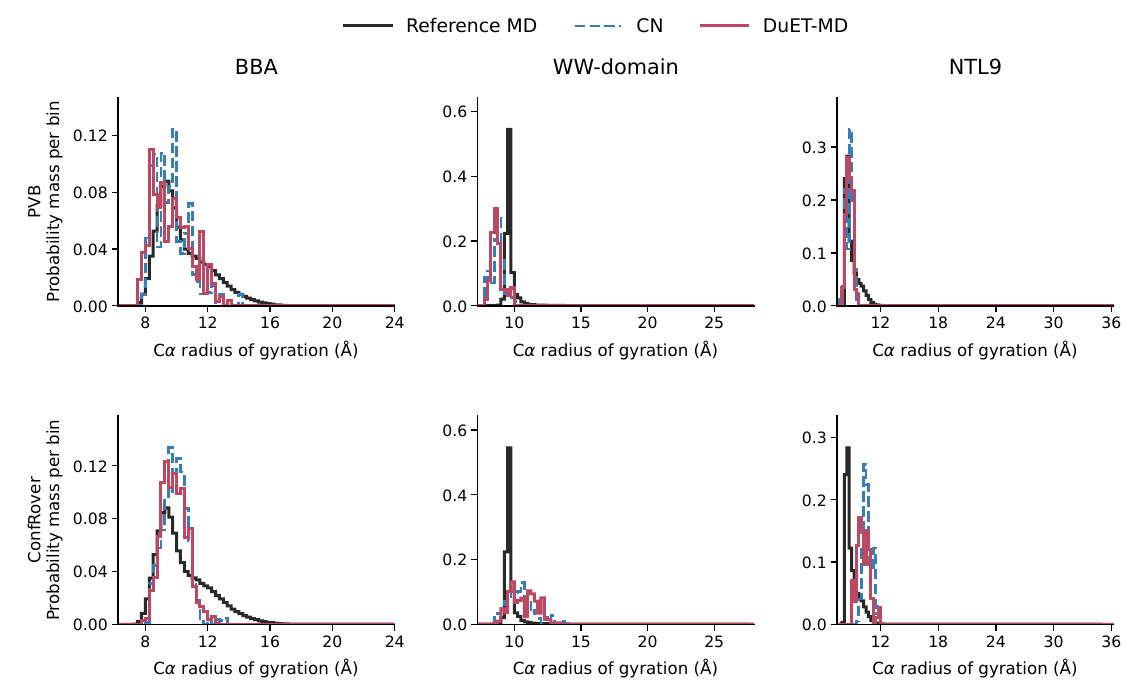}
    \caption{
        Target-conditioned $R_g$ distributions for
        BBA, WW-domain, and NTL9 (PVB and ConfRover).
    }
    \label{fig:app_rg_distributions}
\end{figure}

\begin{figure}[ht]
    \centering
    \includegraphics[width=0.95\linewidth]{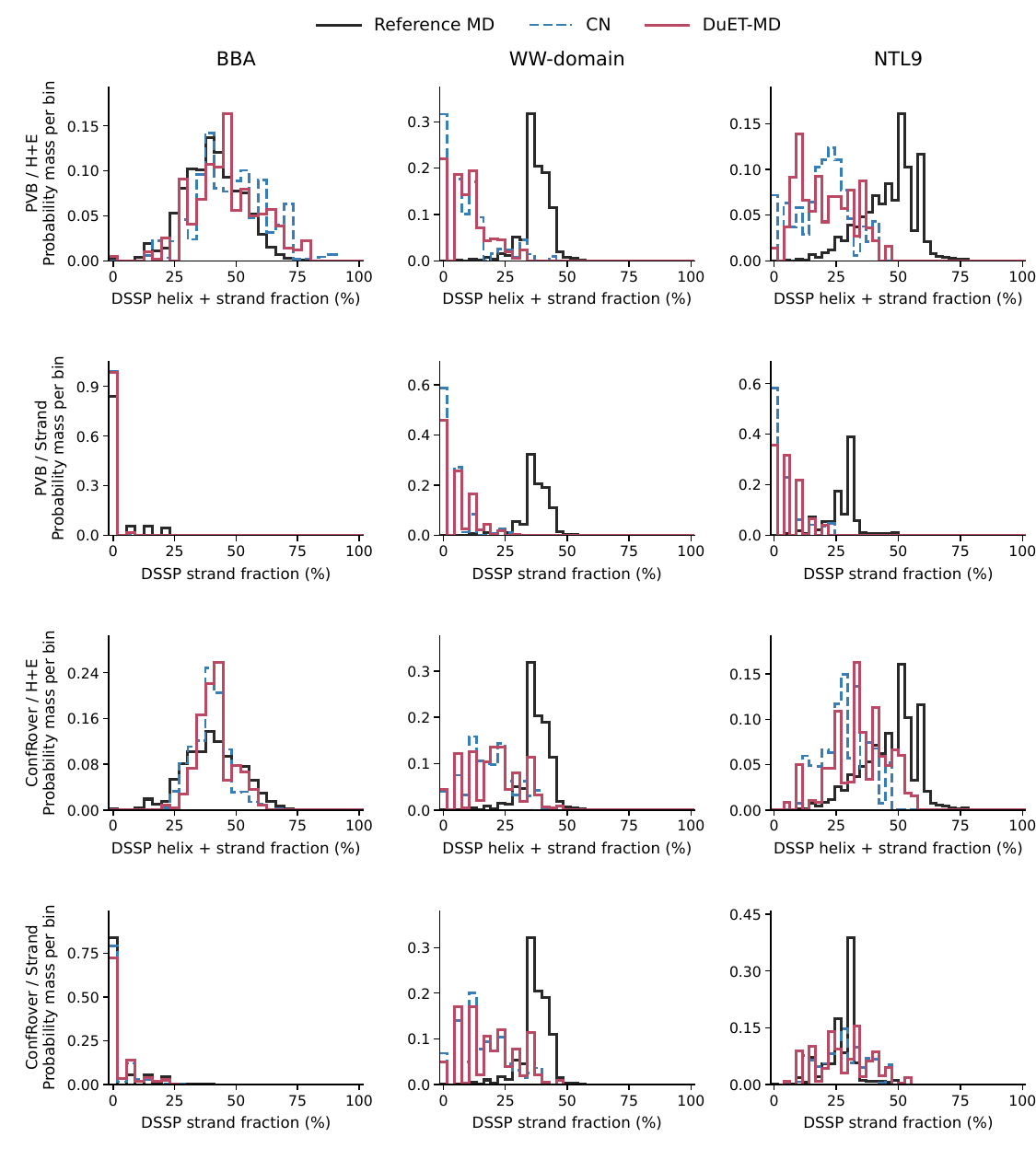}
    \caption{
        Target-conditioned DSSP H+E and strand distributions
        for BBA, WW-domain, and NTL9 (PVB and ConfRover).
    }
    \label{fig:app_ss_distributions}
\end{figure}

\paragraph{Endpoint diversity.}
We evaluate structural diversity using mean pairwise
Kabsch-aligned C$\alpha$ RMSD among target-reaching endpoints,
weighted by terminal particle weights.
Reference MD values are estimated from two sets of
1,024 frames sampled from the MSM-reweighted target distribution.
As shown in Table~\ref{tab:app_endpoint_diversity},
\method{} and CN exhibit broadly comparable endpoint diversity across the evaluated systems.

\begin{table}[t]
    \centering
    \caption{
        Structural diversity of target-reaching endpoints
        measured by mean pairwise C$\alpha$ RMSD (\AA).
    }
    \label{tab:app_endpoint_diversity}

    \fitbox{\begin{tabular}{@{}llccc@{}}
        \toprule
        Backbone & Protein & CN & \method{} & MD reference \\
        \midrule
        PVB & BBA       & 6.03 & 6.21 & 6.8 \\
            & WW-domain & 7.33 & 7.20 & 3.0 \\
            & NTL9      & 6.73 & 6.53 & 3.8 \\
        ConfRover & BBA & 5.67 & 5.92 & 6.8 \\
        \bottomrule
    \end{tabular}}
\end{table}

\FloatBarrier
\subsection{Temporal Structural Continuity}
\label{app:temporal_continuity}

\paragraph{Evaluation protocol.}
We assess temporal structural continuity using consecutive-frame
Kabsch-aligned C$\alpha$ RMSD on raw trajectories.
We report the mean and upper-tail percentiles (P95/P99),
using terminal trajectory weights for CN and \method{},
uniform weights for Frozen, and equal contributions
from 30 runs.

\begin{table}[!htbp]
    \centering
    \caption{
        Consecutive-frame C$\alpha$ RMSD (\AA).
        Mean and upper-tail percentiles are computed
        from raw trajectories using terminal particle
        weights and equal run weighting.
        Lower values indicate smaller structural steps.
    }
    \label{tab:app_step_rmsd}

    \setlength{\tabcolsep}{6pt}
    \renewcommand{\arraystretch}{1.1}
    \fitbox{\begin{tabular}{@{}llccc@{}}
        \toprule
        Protein & Method & Mean & P95 & P99 \\
        \midrule
        \multicolumn{5}{@{}l}{\textbf{PVB}} \\
        BBA & Frozen     & 1.13 & 1.65 & 1.92 \\
            & CN         & 1.12 & 1.65 & 1.95 \\
            & \method{}  & 1.13 & 1.65 & 1.99 \\
        WW-domain & Frozen    & 0.85 & 1.21 & 1.42 \\
                  & CN        & 0.89 & 1.26 & 1.47 \\
                  & \method{} & 0.90 & 1.28 & 1.47 \\
        NTL9 & Frozen    & 0.91 & 1.26 & 1.46 \\
             & CN        & 0.89 & 1.25 & 1.46 \\
             & \method{} & 0.90 & 1.27 & 1.48 \\
        \midrule
        \multicolumn{5}{@{}l}{\textbf{ConfRover}} \\
        BBA & Frozen     & 3.29 & 6.07 & 7.71 \\
            & CN         & 2.92 & 5.56 & 7.22 \\
            & \method{}  & 2.98 & 5.47 & 7.30 \\
        WW-domain & Frozen    & 3.40 & 6.20 & 8.30 \\
                  & CN        & 2.70 & 4.95 & 7.62 \\
                  & \method{} & 2.75 & 5.12 & 7.35 \\
        NTL9 & Frozen    & 2.53 & 4.05 & 5.21 \\
             & CN        & 2.33 & 3.70 & 4.73 \\
             & \method{} & 2.19 & 3.38 & 4.41 \\
        \bottomrule
    \end{tabular}}
\end{table}

\paragraph{Results.}
Table~\ref{tab:app_step_rmsd} shows that, across both backbones,
\method{} exhibits consecutive-frame RMSD distributions broadly
comparable to CN, including their upper-tail statistics.
These results indicate that improved target reaching
is not accompanied by a pronounced increase in large
frame-to-frame structural changes.
The analysis characterizes structural continuity at
the surrogate's nominal transition intervals.
\par\endgroup

\end{document}